\documentclass[sigconf,nonacm]{acmart}

\AtBeginDocument{%
  }

\usepackage{booktabs}
\usepackage{array}
\usepackage{graphicx}
\usepackage{amsmath,amsthm}
\usepackage{microtype}
\usepackage{xcolor}
\usepackage{algorithm}
\usepackage{algpseudocode}
\usepackage{placeins}
\usepackage{hyperref}

\copyrightyear{2027}
\acmYear{2027}
\newtheorem{theorem}{Theorem}

\title{How Many Training Runs Are Enough? Certifying Group-Disparity Decisions in Stochastic Recommenders}

\author{Xianghui Meng}
\orcid{0009-0000-9421-8243}
\email{margretmeng1020@gmail.com}
\affiliation{\institution{The University of Hong Kong}\city{Hong Kong}\country{Hong Kong}}
\author{Jionghao Lin}
\orcid{0000-0003-3320-3907}
\authornote{Corresponding author.}
\email{jionghao@hku.hk}
\affiliation{\institution{The University of Hong Kong}\city{Hong Kong}\country{Hong Kong}}
\renewcommand{\shortauthors}{Xianghui Meng and Jionghao Lin}

\begin{abstract}
Retraining a recommender with different random seeds can change which user
group appears to fare worst. A fixed run count alone does not establish
whether an observed disparity reflects a difference in mean risk across
retrainings. We introduce an audit that compares groups within each training
run and certifies a prespecified conclusion only when every mean risk vector
in a simultaneous confidence region supports it. Our analysis identifies a
key determinant of the required run count: the variance of within-run risk
differences relative to the squared distance from the decision boundary.
We use pilot runs to plan an independent audit in two ways: Certified
provides a finite-sample planning guarantee under the stated assumptions,
while Guarded uses empirical calibration. Across 6,400 controlled trials,
the audit certified no decisions with 50 runs per trial and 4,683 with
5,000 runs per trial. Certified issued 1,600 finite plans and Guarded
issued 5,332, with no observed planning failures. Across 30 configurations
from four recommender families, Guarded issued 20 plans, and independent
audits confirmed all 20 conclusions. These evidence requirements can
exceed practical limits: none of the 24 private-training workflows met
an illustrative composed privacy limit of $\varepsilon\leq16$.
\end{abstract}



\begin{document}
\maketitle

\section{Introduction}

Recommender systems are evaluated not only by aggregate utility but also by
how recommendation quality differs across user groups
\cite{ekstrand2018all,li2021user}. Group-level conclusions often rely on a small fixed number of random seeds,
although retraining the same procedure can change subgroup outcomes
\cite{ganesh2023seed,amir2021randomseeds}. A stochastic training procedure
induces a distribution over trained recommenders, so conclusions such as
``group $g$ is uniquely worst'' or ``no material group disparity is present''
concern the distribution induced by retraining rather than any single fitted
instance. The number of independent retrainings is therefore part of the
evidence behind the claim. This paper asks: \emph{how many retrainings are
enough to support the particular group-disparity decision being reported?}

Prior multi-run analyses quantify training variability~\cite{ganesh2023seed},
while random-seed power analysis determines the number of runs needed for a
prespecified scalar comparison~\cite{colas2018seeds}. Recent
work also asks when repeated retraining can stop when the objective is to
search for a less discriminatory realized model~\cite{hays2026statistical}.
A multi-group disparity decision has a different evidence structure: each
retraining jointly reveals outcomes for all groups, the resulting comparisons
are paired through the same realization of training randomness, and the
decision may be controlled by whichever comparison lies closest to its
boundary. Two recommender configurations with similar aggregate utility can
therefore require very different numbers of retrainings before the same type
of group-level conclusion is supported. The relevant experimental-design
quantity is not a universal seed count, but the amount of stochastic-training
evidence required by a specified decision.

We treat training-run count as a \emph{decision-specific evidence budget}.
Each independent release yields a paired vector of group risks. From the
observed releases, we construct a simultaneous confidence region for the mean
group-risk vector and certify a prespecified decision only when that region
lies entirely inside the corresponding decision region; otherwise, the audit
abstains. This fail-closed construction controls erroneous definitive
certification at finite sample sizes. The amount of evidence required for
containment is governed by paired retraining variance relative to squared
distance from the relevant decision boundary, $v/m^2$. Complementary lower
and achievable analyses identify this characteristic scale and yield a
decision-level \emph{auditability index}. The resulting index turns
retraining variability from a descriptive sensitivity into a measure of
decision-specific evidence complexity: large boundary margins and stable
paired comparisons require fewer runs, whereas small margins or high paired
variability require more.

Pilot margins and paired variances then determine a budget for a disjoint
future audit. \textsc{CertifiedSeedBudget} uses simultaneous pilot bounds
valid before target selection; \textsc{GuardedSeedBudget} uses bootstrap
quantiles and a target-stability guard. Both use the same fail-closed
future audit, but only Certified has a distribution-free pilot-side guarantee. Under
the stated bounded confidence intervals, 50 training runs certify none of
6,400 controlled decisions and 5,000 runs certify 4,683. Certified issues
1,600 finite plans and Guarded issues 5,332; their median requested future
budgets are 15,000 and 10,000 runs, respectively. In 30 prospectively fixed
recommender configurations from four model families, Guarded issues 20 plans
and all 20 executed future audits confirm. The resulting evidence requirements
can be substantial in both computation and composed privacy cost.

\paragraph{Contributions.}
We make three contributions.
\textbf{(1) Decision certification under retraining randomness.}
We formulate group-disparity decisions for stochastic recommenders over the
mean of the induced release distribution, with each independent release
providing paired evidence across groups. This formulation enables
simultaneous, fail-closed certification of prespecified multi-group decisions
from stochastic-training evidence.
\textbf{(2) Decision-specific auditability.}
Through complementary lower and achievable analyses, we identify paired
retraining variance relative to squared decision-boundary margin, $v/m^2$, as
the leading evidence-complexity scale and derive an auditability index
that explains why required training-run budgets differ across decisions and
configurations.
\textbf{(3) Prospective evidence budgeting.}
We convert pilot estimates of decision margin and paired variability into a
budget for a disjoint future audit, with non-issuance when the available pilot
evidence does not support a finite plan. Certified and Guarded instantiate
distinct safety--availability--cost operating points, which we evaluate across
controlled geometries, held-out settings, prospectively fixed recommender
configurations, and independent fresh retraining.

\section{Related Work}

Recommender evaluation considers group-level outcomes alongside aggregate
utility. Prior work studies disparities across users, fairness objectives
for filtering and ranking, and two-sided recommendation platforms
\cite{beutel2017beyond,ekstrand2018all,beutel2019pairwisefairness,
li2021user,patro2020fairrec,deldjoo2024fairnesssurvey}. Related methods optimize
recommendation quality under uneven group outcomes through worst-case,
distributionally robust, safe, and minimax objectives
\cite{wen2022dro,nakagawa2023safecf,charya2025cvarseq}. These works establish
which group-level outcomes are consequential and how they can be measured or
optimized. We study a complementary inferential question: when the recommender
is produced by a stochastic training procedure, how much independent
retraining evidence is needed before a prespecified group-level conclusion is
supported?

Repeated training can produce substantial variation even when the learning
pipeline and data are fixed
\cite{reimers2017distributions,henderson2018deep,bouthillier2021variance}.
This variation can propagate to subgroup outcomes and fairness measurements
\cite{qian2021fixedseed,amir2021randomseeds,ganesh2023seed}, while model
multiplicity shows that models with similar aggregate performance can differ
on other decision-relevant properties
\cite{black2022model,coston2021fairnessset}. One independent retraining yields a paired vector of group risks;
repeated vectors provide evidence about a decision for their mean.

Statistical fairness auditing, risk control, and evidence planning provide the
closest inferential foundations. Fairness tests and auditing procedures
quantify uncertainty in group-level conclusions
\cite{si2021testing,cherian2024fairnessauditing}, while risk-control frameworks
provide finite-sample guarantees for prespecified risk objectives
\cite{bates2021riskcontrol,zhang2024fairrisk,flowers2025crc}. Random-seed power
analysis sizes a prespecified scalar comparison between learning procedures
\cite{colas2018seeds}, and fairness-audit sample-size calculations determine
observation requirements for fixed predictive systems
\cite{singh2023fairnesssamplesize}. Recent work also asks when repeated
retraining is sufficient for fairness-related model search, formulating the
search for a less discriminatory realized model as an optimal-stopping
problem~\cite{hays2026statistical}. Here the target is a prespecified decision region for mean group risk,
with a separate pilot budgeting an independent future audit. Best-arm and multi-objective
identification relate sample complexity to separations among competing
alternatives
\cite{audibert2010bestarm,kaufmann2016optimal,jamieson2014lil,
garivier2016trackstop,chen2025multiobjectivebai}. Our release-level pairing lets each run jointly measure all groups.

\section{Problem Formulation}
\label{sec:problem}

Fix a training configuration $q$, including the dataset, recommender
architecture, training procedure, and hyperparameters. Independent stochastic replication under $q$ induces a distribution
$\mathbb{P}_q$ over evaluated releases. We call one independent replication a
\emph{release}; when the risk definition uses a matched non-private companion,
that companion is part of the same statistical sampling unit. Release $r$ produces risks for $G$ prespecified groups,
\begin{equation}
\mathbf{R}_r=(R_{1,r},\ldots,R_{G,r})\in[0,1]^G,
\quad
\boldsymbol{\mu}
=
\mathbb{E}_{\mathbb{P}_q}[\mathbf{R}_r],
\label{eq:release-vector}
\end{equation}
where $\boldsymbol{\mu}=(\mu_1,\ldots,\mu_G)$ is the mean group-risk vector of
the release distribution. Throughout, releases are i.i.d.\ under the fixed
configuration. All inference conditions on the dataset, split, group
construction, hyperparameters, and evaluation protocol; it measures
retraining uncertainty, not sampling uncertainty in a new user population.
The mean is a property of the stochastic training procedure, while a deployed
model is one realization and need not satisfy the same group decision. The
concrete group and risk constructions are specified in
Section~\ref{sec:exp-design}.

One release jointly determines all group-risk coordinates, so comparisons
between groups are naturally paired within release. Let
$\mathcal P=\{(g,h):1\leq g<h\leq G\}$ and
$K=|\mathcal P|=\binom{G}{2}$. For $p=(g,h)\in\mathcal P$, define
\begin{equation}
Z_{p,r}=R_{g,r}-R_{h,r},
\quad
\Delta_p=\mathbb{E}[Z_{p,r}]=\mu_g-\mu_h,
\quad
v_p=\operatorname{Var}(Z_{p,r}).
\label{eq:paired-gap}
\end{equation}
For the reverse orientation, set
$Z_{h,g,r}=-Z_{g,h,r}$,
$\Delta_{h,g}=-\Delta_{g,h}$, and
$v_{h,g}=v_{g,h}$.
A \emph{release budget} $B$ is the number of independent releases allocated
to an audit of $\boldsymbol{\mu}$.

We consider two prespecified group-disparity decisions. A group $g$ is
\emph{uniquely worst} when its mean risk exceeds every other group's by more
than a separation threshold $\delta_{\mathrm{cert}}>0$:
\begin{equation}
\mathcal{D}_{\mathrm{Unique}}(g)
=
\left\{
\boldsymbol{\mu}:
\mu_g-\mu_h>\delta_{\mathrm{cert}}
\ \forall h\neq g
\right\}.
\label{eq:unique-region}
\end{equation}
A \emph{no-material-disparity} decision holds when the range of mean group
risks is at most $\tau>0$:
\begin{equation}
\mathcal{D}_{\mathrm{NoMat}}
=
\left\{
\boldsymbol{\mu}:
\max_g\mu_g-\min_g\mu_g\leq\tau
\right\}.
\label{eq:nomat-region}
\end{equation}
Let
$\mathfrak D=
\{\mathcal D_{\mathrm{NoMat}}\}
\cup
\{\mathcal D_{\mathrm{Unique}}(g):g\in[G]\}$
denote the family of definitive decision regions. These regions encode distinct
claims and may overlap: \textsc{Unique} concerns resolved ordering beyond
$\delta_{\mathrm{cert}}$, whereas \textsc{NoMaterial} concerns whether the
overall risk range exceeds the materiality threshold $\tau$. For prospective
target selection, when both are supportable, we give \textsc{NoMaterial}
precedence, reflecting the materiality interpretation of $\tau$.

The amount of uncertainty a decision can tolerate is determined by its
distance to the relevant boundary. Define
\begin{align}
m_{\mathrm U}(g;\boldsymbol{\mu})
&=
\min_{h\neq g}
\bigl(\mu_g-\mu_h-\delta_{\mathrm{cert}}\bigr),
\label{eq:unique-margin}
\\
m_{\mathrm N}(\boldsymbol{\mu})
&=
\min_{g<h}
\bigl\{\tau-|\mu_g-\mu_h|\bigr\}
=
\tau-\bigl(\max_g\mu_g-\min_g\mu_g\bigr).
\label{eq:nomat-margin}
\end{align}
A target lies in the interior of its decision region exactly when its
corresponding margin is positive.

We study two evidence problems. The first is \emph{fixed-budget
certification}. Given $B$ observed releases, an audit $\mathcal A_B$ may
certify a definitive region or abstain. Its safety error is certificate false
sufficiency (CFS):
\begin{equation}
\mathrm{CFS}_B
=
\left\{
\exists\,\mathcal D\in\mathfrak D:
\operatorname{Cert}(\mathcal D)\in\mathcal A_B,
\quad
\boldsymbol{\mu}\notin\mathcal D
\right\}.
\label{eq:cfs-event}
\end{equation}

The second problem is \emph{prospective evidence planning}. From an independent
pilot block $\mathbf R^{\mathrm{pilot}}_{1:n_p}$, a planner returns either no
finite plan or a target region and an admissible future budget,
\begin{equation}
\Pi(\mathbf R^{\mathrm{pilot}}_{1:n_p})
\in
\{\bot\}\cup(\mathfrak D\times\mathcal G),
\quad
\mathcal G=\{B_1<\cdots<B_J\}.
\label{eq:planner-output}
\end{equation}
A finite plan $(\widetilde{\mathcal D},B)$ is evaluated on $B$ fresh releases
that are independent of the pilot. Planning failure occurs when the nominated
target is false or the requested budget fails to confirm a true target:
\begin{equation}
\mathrm{PFR}
=
\left\{
\Pi=(\widetilde{\mathcal D},B):
\boldsymbol{\mu}\notin\widetilde{\mathcal D}
\ \text{or}\
\operatorname{Cert}(\widetilde{\mathcal D})
\notin\mathcal A'_B
\right\}.
\label{eq:pfr-event}
\end{equation}
We report the two components separately as
$\mathrm{PFR}_{\mathrm{target}}$ and
$\mathrm{PFR}_{\mathrm{budget}}$.
Because zero issuance trivially avoids PFR, we also report conservative
planning failure (CPF): non-issuance when some target and admissible budget
would achieve the required future-audit reliability.

\section{Method}
\label{sec:method}

\begin{figure*}[t]
    \centering
    \includegraphics[width=\textwidth]{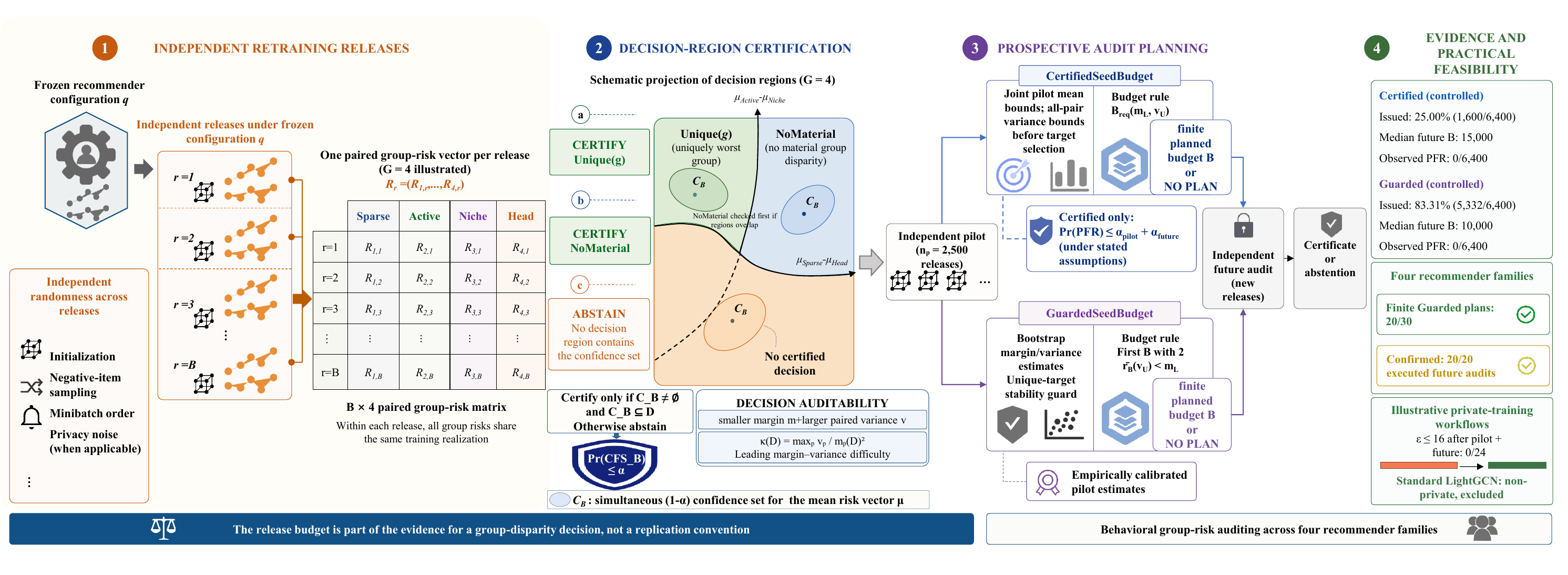}
    \caption{Overview of decision-specific certification and prospective audit
    budgeting. Independent releases yield paired group-risk vectors; containment
    certifies decisions, margin and paired variance determine auditability, and
    pilot evidence selects a disjoint future-audit budget.}
    \Description{A four-part diagram showing stochastic releases, paired
    group-risk certification, Certified and Guarded planning, and an
    independent future audit.}
    \label{fig:overview}
\end{figure*}

Figure~\ref{fig:overview} summarizes the framework. We certify decisions by
simultaneous confidence-set containment, characterize their evidence complexity
through boundary margin and paired retraining variance, and invert the same
scale to budget a disjoint future audit. Certified and Guarded are two
pilot-side operating points.

\subsection{Fail-Closed Decision Certification}
\label{sec:method-audit}

For a fixed audit budget $B\geq2$, estimate each paired contrast by
\begin{equation}
\widehat{\Delta}_{p,B}
=
\frac{1}{B}\sum_{r=1}^{B}Z_{p,r},
\quad
\widehat v_{p,B}
=
\frac{1}{B-1}
\sum_{r=1}^{B}
\left(Z_{p,r}-\widehat{\Delta}_{p,B}\right)^2.
\label{eq:pair-estimates}
\end{equation}
Since $Z_{p,r}\in[-1,1]$, applying the empirical-Bernstein bound of
Maurer and Pontil~\cite{maurer2009empirical} after affine rescaling gives the
two-sided radius
\begin{equation}
r_{p,B}(\alpha)
=
\sqrt{
\frac{2\widehat v_{p,B}\ell_\alpha}{B}
}
+
\frac{14\ell_\alpha}{3(B-1)},
\quad
\ell_\alpha
=
\log\!\left(\frac{4K}{\alpha}\right).
\label{eq:paired-eb-radius}
\end{equation}
Define
\begin{equation}
I_{p,B}(\alpha)
=
\left[
\widehat{\Delta}_{p,B}-r_{p,B}(\alpha),
\widehat{\Delta}_{p,B}+r_{p,B}(\alpha)
\right]\cap[-1,1].
\label{eq:paired-eb-interval}
\end{equation}
Allocating the total error simultaneously across the $K$ pairwise comparisons
yields the confidence polytope
\begin{equation}
C_B(\alpha)
=
\left\{
\mathbf u\in[0,1]^G:
u_g-u_h\in I_{(g,h),B}(\alpha)
\ \forall(g,h)\in\mathcal P
\right\},
\label{eq:confidence-region}
\end{equation}
with
$\Pr\{\boldsymbol{\mu}\in C_B(\alpha)\}\geq1-\alpha$.

Certification is fail-closed:
\begin{equation}
\mathcal A_B
=
\left\{
\operatorname{Cert}(\mathcal D):
\mathcal D\in\mathfrak D,\;
C_B(\alpha)\neq\varnothing,\;
C_B(\alpha)\subseteq\mathcal D
\right\}.
\label{eq:certification-rule}
\end{equation}
If no region satisfies containment, the audit abstains.

\begin{theorem}[Finite-sample certification guarantee]
\label{thm:decision-region}
The containment audit satisfies
\begin{equation}
\Pr(\mathrm{CFS}_B)\leq\alpha .
\label{eq:cfs-bound}
\end{equation}
\end{theorem}

\begin{proof}[Proof sketch]
If $\boldsymbol{\mu}\in C_B(\alpha)$ and
$C_B(\alpha)\subseteq\mathcal D$, then
$\boldsymbol{\mu}\in\mathcal D$. Hence a false certificate implies
$\boldsymbol{\mu}\notin C_B(\alpha)$, whose probability is at most $\alpha$.
\end{proof}

\subsection{Characterizing Auditability}
\label{sec:method-scale}

For a target decision, only comparisons defining its boundary determine
containment. Let
\begin{equation}
\mathcal P(\mathcal D_{\mathrm{Unique}}(g))
=
\{(g,h):h\neq g\},
\quad
\mathcal P(\mathcal D_{\mathrm{NoMat}})
=
\{(g,h):g<h\}.
\label{eq:target-pairs}
\end{equation}
For a relevant pair $p=(g,h)$, define
\begin{equation}
m_p(\mathcal D)
=
\begin{cases}
\mu_g-\mu_h-\delta_{\mathrm{cert}},
&
\mathcal D=\mathcal D_{\mathrm{Unique}}(g),
\\[1mm]
\tau-|\mu_g-\mu_h|,
&
\mathcal D=\mathcal D_{\mathrm{NoMat}}.
\end{cases}
\label{eq:pairwise-margin}
\end{equation}
The minima of these pairwise margins recover
Eqs.~\eqref{eq:unique-margin}--\eqref{eq:nomat-margin}.

The following bounded construction identifies the local release-complexity
scale.

\begin{theorem}[Bounded hard-family lower bound]
\label{thm:hard-family}
Fix one pair and let $\eta\in(0,1/2)$, $v\in(0,1]$, and
$a=\sqrt v$. Suppose a baseline gap $\delta$ and increment $m>0$ satisfy
\begin{equation}
|\delta|\leq a(1-2\eta),
\quad
|\delta+m|\leq a(1-2\eta).
\label{eq:hard-family-feasibility}
\end{equation}
Then there exist two release laws $P$ and $Q$, identical in all nuisance
coordinates, whose paired means are $\delta$ and $\delta+m$, whose paired
variances are at most $v$, and whose KL divergence satisfies
\begin{equation}
D_{\mathrm{KL}}(P\|Q)
\leq
\frac{m^2}{4\eta(1-\eta)v}.
\label{eq:hard-family-kl}
\end{equation}
Consequently, any test with type-I and type-II errors both at most
$\alpha<1/4$ requires
\begin{equation}
B
\geq
4\eta(1-\eta)
\frac{v}{m^2}
\log\frac{1}{4\alpha}.
\label{eq:hard-family-lower}
\end{equation}
\end{theorem}

\begin{proof}[Proof sketch]
Set
$p=(1+\delta/a)/2$ and
$q=(1+(\delta+m)/a)/2$.
Condition~\eqref{eq:hard-family-feasibility} gives
$p,q\in[\eta,1-\eta]$.
For $X\sim\mathrm{Bernoulli}(p)$ or
$\mathrm{Bernoulli}(q)$, let
$Z=a(2X-1)$ and embed it as
$R_g=(1+Z)/2$ and $R_h=(1-Z)/2$.
The two laws have the required means and variances. Bernoulli KL satisfies
$D_{\mathrm{KL}}(P\|Q)
\leq m^2/[4\eta(1-\eta)v]$;
the Bretagnolle--Huber inequality applied to $B$ product observations yields
Eq.~\eqref{eq:hard-family-lower}.
\end{proof}

For a \textsc{Unique} decision, the construction applies to the closest
competitor; for \textsc{NoMaterial}, it applies to the pair nearest the
materiality boundary. The empirical-Bernstein certificate supplies the
complementary achievable side: its leading uncertainty term is
$\sqrt{v\log(K/\alpha)/B}$, so resolving a positive margin $m$ has the same
leading $v/m^2$ dependence. This motivates the decision auditability index
\begin{equation}
\kappa(\mathcal D)
=
\max_{p\in\mathcal P(\mathcal D)}
\frac{v_p}{m_p(\mathcal D)^2},
\quad
m_p(\mathcal D)>0.
\label{eq:kappa}
\end{equation}
Larger $\kappa$ corresponds to a smaller boundary margin, greater paired
retraining variability, or both, and therefore to a larger evidence
requirement. This is a leading variance--margin scale, not an exact
multi-group sample-complexity identity: confidence allocation, the number
of simultaneous comparisons, bounded-range terms, and the budget grid also
enter the finite-sample requirement.

\subsection{Planning Independent Retraining Budgets}
\label{sec:method-planning}

Suppose a pilot nominates a target
$\widetilde{\mathcal D}$ and supplies a lower margin bound $m_L>0$ and upper
paired-variance bound $v_U\geq0$ for every
$p\in\mathcal P(\widetilde{\mathcal D})$.
Let
$K_{\mathcal D}=|\mathcal P(\widetilde{\mathcal D})|$
and split the future-audit error budget as
\begin{equation}
\alpha_\mu+\alpha_v=\alpha_{\mathrm{future}},
\quad
\alpha_\mu,\alpha_v>0.
\label{eq:planning-alpha-split}
\end{equation}

For a future audit of size $B$, the Maurer--Pontil variance inequality gives,
simultaneously over the relevant pairs,
\begin{equation}
\sqrt{\widehat v_{p,B}}
\leq
s_B(v_U;\alpha_v)
:=
\sqrt{v_U}
+
\sqrt{
\frac{8\log(K_{\mathcal D}/\alpha_v)}{B-1}
}
\label{eq:future-sd-upper}
\end{equation}
with probability at least $1-\alpha_v$.
The future mean intervals retain the all-pair simultaneous audit, with
\begin{equation}
\ell_\mu
=
\log\!\left(\frac{4K}{\alpha_\mu}\right),
\quad
\overline r_B(v_U;\alpha_\mu,\alpha_v)
=
\sqrt{\frac{2\ell_\mu}{B}}
s_B(v_U;\alpha_v)
+
\frac{14\ell_\mu}{3(B-1)}.
\label{eq:planning-radius}
\end{equation}

Containment requires a factor of two because both the true contrast and any
contrast admitted by the confidence region may lie one radius from the
observed estimate. We therefore define
\begin{equation}
B_{\mathrm{req}}
(m_L,v_U;\alpha_{\mathrm{future}})
=
\min
\left\{
B\in\mathcal G:
2\overline r_B(v_U;\alpha_\mu,\alpha_v)<m_L
\right\},
\label{eq:breq}
\end{equation}
with $B_{\mathrm{req}}=\infty$ when no admissible grid point qualifies. We use
the symmetric split
$\alpha_\mu=\alpha_v=\alpha_{\mathrm{future}}/2$. Even at $v_U=0$, a finite plan requires
$B>1+28\ell_\mu/(3m_L)$ because of the bounded-range term.
Let $\mathcal A'_B$ denote the containment audit in
Eq.~\eqref{eq:certification-rule} applied to the independent future block
with $\alpha=\alpha_\mu$.

\begin{theorem}[Pilot-to-future audit guarantee]
\label{thm:planning-pfr}
Suppose pilot and future releases are independent and a finite plan
$(\widetilde{\mathcal D},B)$ satisfies
$B\geq
B_{\mathrm{req}}(m_L,v_U;\alpha_{\mathrm{future}})$.
If
$\boldsymbol{\mu}\in\widetilde{\mathcal D}$ and
\begin{equation}
m_p(\widetilde{\mathcal D})\geq m_L,
\quad
v_p\leq v_U
\quad
\forall p\in\mathcal P(\widetilde{\mathcal D}),
\label{eq:pilot-conservatism}
\end{equation}
then
\begin{equation}
\Pr_{\mathrm{future}}
\left\{
\operatorname{Cert}(\widetilde{\mathcal D})
\notin\mathcal A'_B
\mid
\mathbf R^{\mathrm{pilot}}_{1:n_p}
\right\}
\leq
\alpha_{\mathrm{future}}.
\label{eq:conditional-planning-bound}
\end{equation}
If finite pilot emissions violate either the target or
Eq.~\eqref{eq:pilot-conservatism} with probability at most
$\alpha_{\mathrm{pilot}}$, then
\begin{equation}
\Pr(\mathrm{PFR})
\leq
\alpha_{\mathrm{pilot}}
+
\alpha_{\mathrm{future}}.
\label{eq:unconditional-planning-bound}
\end{equation}
\end{theorem}

\begin{proof}[Proof sketch]
With probability at least $1-\alpha_v$, future sample variances satisfy
Eq.~\eqref{eq:future-sd-upper}; with probability at least $1-\alpha_\mu$, the
future empirical-Bernstein intervals cover all paired means. On their
intersection, any contrast admitted by the confidence polytope is within
$2\overline r_B$ of its population value.
Equation~\eqref{eq:breq} makes this smaller than every relevant boundary
margin, implying
$C_B(\alpha_\mu)\subseteq\widetilde{\mathcal D}$.
The two future errors sum to $\alpha_{\mathrm{future}}$, and adding the
pilot-side failure event gives the unconditional bound.
\end{proof}

\subsection{Certified and Guarded Operating Points}
\label{sec:method-planners}

Both planners use Eq.~\eqref{eq:breq}; they differ in how the pilot constructs
the target and the pair $(m_L,v_U)$.

\paragraph{\textsc{CertifiedSeedBudget}.}
Certified forms the pilot confidence polytope from simultaneous mean
intervals at level $1-\alpha_{\mu,\mathrm{pilot}}$. It selects a target only
when that nonempty polytope is contained in its decision region, giving
\textsc{NoMaterial} precedence over \textsc{Unique}. For a nominated Unique
group $\tilde g$, the positive margin lower bound is
\begin{equation}
 m_L^{\mathrm{cert}}=
 \min_{h\ne\tilde g}
 \left\{\inf_{\mathbf u\in C_{n_p}^{\mathrm{pilot}}}
 (u_{\tilde g}-u_h)-\delta_{\mathrm{cert}}\right\}.
 \label{eq:certified-margin}
\end{equation}
For \textsc{NoMaterial}, it is the infimum of
$\tau-(\max_g u_g-\min_g u_g)$ over the same polytope.
Variance bounds must also remain valid after data-dependent target selection.
We therefore bound \emph{all} $K$ prespecified pairs before selecting a
region. With $\alpha_{v,\mathrm{pilot}}>0$, define
\begin{equation}
\begin{aligned}
 U_{p,n_p}&=\min\!\left\{1,
 \left(\sqrt{\widehat v_{p,n_p}}+
 \sqrt{\frac{8\log(K/\alpha_{v,\mathrm{pilot}})}{n_p-1}}
 \right)^2\right\},\\[-1pt]
 v_U^{\mathrm{cert}}&=\max_{p\in\mathcal P(\widetilde{\mathcal D})}U_{p,n_p}.
\end{aligned}
 \label{eq:certified-variance}
\end{equation}
A union bound controls every variance before the comparison family
for the selected target is known. Combining this with pilot mean coverage yields simultaneous pilot
validity at level $1-\alpha_{\mathrm{pilot}}$, where
$\alpha_{\mu,\mathrm{pilot}}+\alpha_{v,\mathrm{pilot}}=
\alpha_{\mathrm{pilot}}$. Certified issues the smallest admissible budget
satisfying Eq.~\eqref{eq:breq}, or abstains. Theorem~\ref{thm:planning-pfr}
then controls unconditional planning failure across all pilots under the stated independence assumptions.

\paragraph{\textsc{GuardedSeedBudget}.}
Guarded uses release-level bootstrap to obtain a higher-availability pilot
characterization while preserving the same independent future audit. Complete
release vectors are resampled, so all within-release group coordinates remain
paired.

\begin{algorithm}[t]
\caption{\textsc{GuardedSeedBudget}}
\label{alg:guarded}
\begin{algorithmic}[1]
\Require Pilot releases $\mathbf R_{1:n_p}$,
$(\delta_{\mathrm{cert}},\tau)$,
$\alpha_{\mathrm{pilot}}$,
$\alpha_{\mathrm{future}}$,
budget grid $\mathcal G$, bootstrap count $M_{\mathrm{boot}}$
\State Compute pilot group means, paired variances, range
$\widehat\Gamma$, and pilot confidence polytope $C_{n_p}^{\mathrm{pilot}}$
\If{$C_{n_p}^{\mathrm{pilot}}\neq\varnothing$ and
$C_{n_p}^{\mathrm{pilot}}\subseteq\mathcal D_{\mathrm{NoMat}}$}
    \State $\widetilde{\mathcal D}\gets\mathcal D_{\mathrm{NoMat}}$
\Else
    \State $\widehat g\gets\arg\max_g\widehat\mu_g$ under the fixed tie order
    \State
    $\widehat m\gets
    \min_{h\neq\widehat g}
    (\widehat\mu_{\widehat g}-\widehat\mu_h-\delta_{\mathrm{cert}})$
    \If{$\widehat\Gamma\leq\tau$ or $\widehat m\leq0$}
        \State \Return $\bot$
    \EndIf
    \State $\widetilde{\mathcal D}
    \gets\mathcal D_{\mathrm{Unique}}(\widehat g)$
\EndIf
\For{$b=1,\ldots,M_{\mathrm{boot}}$}
    \State Resample $n_p$ complete release vectors with replacement
    \State Compute bootstrap means and paired variances
    \If{$\widetilde{\mathcal D}
    =\mathcal D_{\mathrm{Unique}}(\widehat g)$}
        \State
        $g^{(b)}\gets\arg\max_g\widehat\mu_g^{(b)}$
        \State
        $m^{(b)}
        \gets
        \min_{h\neq\widehat g}
        (\widehat\mu_{\widehat g}^{(b)}
        -\widehat\mu_h^{(b)}
        -\delta_{\mathrm{cert}})$
        \State
        $v^{(b)}
        \gets
        \max_{h\neq\widehat g}\widehat v_{\widehat g,h}^{(b)}$
    \Else
        \State
        $m^{(b)}
        \gets
        \tau-
        (\max_g\widehat\mu_g^{(b)}-\min_g\widehat\mu_g^{(b)})$
        \State
        $v^{(b)}
        \gets
        \max_{g<h}\widehat v_{g,h}^{(b)}$
    \EndIf
\EndFor
\If{\textsc{Unique} and
$\frac{1}{M_{\mathrm{boot}}}
\sum_b
\mathbf 1\{g^{(b)}=\widehat g,\;m^{(b)}>0\}
<
1-\alpha_{\mathrm{pilot}}$}
    \State \Return $\bot$
\EndIf
\State
$m_L\gets
Q_{\alpha_{\mathrm{pilot}}}
(\{m^{(b)}\})$,
\quad
$v_U\gets
Q_{1-\alpha_{\mathrm{pilot}}}
(\{v^{(b)}\})$
\If{$m_L\leq0$ or $v_U$ is nonfinite}
    \State \Return $\bot$
\EndIf
\State Compute
$B_{\mathrm{req}}
(m_L,v_U;\alpha_{\mathrm{future}})$
using Eq.~\eqref{eq:breq}
\State \Return
$(\widetilde{\mathcal D},B_{\mathrm{req}})$
if finite; otherwise return $\bot$
\end{algorithmic}
\end{algorithm}

Theorem~\ref{thm:planning-pfr} applies conditionally when Guarded's
pilot target and scale bounds are valid. Guarded's bootstrap percentiles are empirical estimates, not
distribution-free finite-sample pilot bounds. Its planning failures are
measured empirically; every issued request is judged by the same independent
fail-closed future certificate.

\paragraph{Budget calculation.}
In a single-bottleneck controlled cell with $m=.04$, $v=.002$, and
$n_p=2{,}500$, the pilot gives $\widehat m=.040214663$ and
$\widehat v=.0020007542$. Certified obtains $m_L=.0240759543$ and,
from Eq.~\eqref{eq:certified-variance}, $v_U=.0313954341$.
At $B=10{,}000$, $2\overline r_B=.02412984>m_L$; at $B=15{,}000$,
$2\overline r_B=.01805407<m_L$. Its first admissible request is therefore
$15{,}000$ releases. The pilot mean radius is $.016138708$.
Guarded requests $5{,}000$ on the same pilot; its independent future block
certifies $\mathcal D_{\mathrm{Unique}}(1)$.

\section{Experimental Design}
\label{sec:exp-design}

Our evaluation asks: \textbf{Q1}, what do fixed seed budgets resolve under a
valid certificate? \textbf{Q2}, how does the evidence requirement vary with
paired variance and decision margin? \textbf{Q3}, can a pilot request an
adequate independent future budget? \textbf{Q4}, do these behaviors persist
under independent retraining and other architectures, risks, and groupings?
We also measure computation and privacy expenditure. Controlled populations,
reference-estimated real-model requirements, and executed future audits have
separate evidential roles.

\subsection{Recommender and Group-Risk Instantiation}
\label{sec:exp-instantiation}
\paragraph{Datasets and training.}
We use MovieLens-1M and MovieLens-20M~\cite{harper2015movielens}, HetRec
Last.fm-2K~\cite{cantador2011hetrec}, and Amazon Reviews 2023 Musical
Instruments and Video Games~\cite{hou2024bridging}. Their retained user
counts are $6{,}040$, $138{,}493$, $1{,}877$, $82{,}396$, and $5{,}405$;
retained item counts are $3{,}706$, $26{,}744$, $16{,}950$, $43{,}210$, and
$12{,}310$. MovieLens and Amazon ratings of at least four stars count as
positives; Last.fm uses observed user--artist relations. The split assigns
one held-out test positive and one validation positive to each retained user.
For timestamped MovieLens and Amazon data these are the last two positives;
Last.fm uses a fixed seeded permutation (seed 540) because listening
relations lack timestamps. Training retains at most the latest 20 remaining
positives per user; held-out items never enter model fitting. The resulting capped training interaction counts are
$117{,}421$, $2{,}512{,}840$, $35{,}870$, $572{,}390$, and $104{,}360$.
All four model families share these dataset-specific assignments, evaluation
users, and item-candidate sets. Training-seen and previously observed items
are excluded from ranking candidates with deterministic tie handling.

The primary recommender is Bayesian Personalized Ranking (BPR)
\cite{rendle2009bpr}, using 32-dimensional factors, Adam with learning rate
$.05$, and five epochs. The other model families are private alternating
least squares (DP-ALS), with 32-dimensional implicit factors, ridge
coefficient $.01$, and five alternating cycles; public-item-graph
collaborative filtering (DP-CF), with three LightGCN-style item propagation
layers, 32-dimensional embeddings, and Adam at $.01$; and standard
non-private LightGCN~\cite{he2020lightgcn}, with three user--item
bipartite propagation layers, 32-dimensional factors, Adam at $.001$, and
five epochs. Standard LightGCN averages layer-zero through layer-three
embeddings and optimizes BPR with regularization $10^{-4}$.
The DP-CF graph is formed from public item-metadata TF--IDF features,
retaining ten cosine-nearest item neighbors before symmetrization; standard
LightGCN instead propagates on the capped training-interaction bipartite
graph. In standard LightGCN, a fixed stronger 64-dimensional, ten-epoch
LightGCN supplies the excess-loss reference; its predictions are frozen
before the study. In the private-model families, each release uses a matched
non-private companion as its loss reference. Accordingly, absolute excess
risk across these different reference constructions is not a controlled
architecture-fairness comparison.

Private training uses add/remove user adjacency and Poisson user
sampling. Complete-user contributions are clipped at $C=1$ before
Gaussian perturbation.
Gradient updates in DP-BPR and DP-CF normalize the noisy sum by the fixed
expected user batch size $q_dN_d$. DP-ALS instead clips and perturbs full
user-level sufficient-statistic blocks before shared item-factor updates.
Public-item-graph DP-CF assumes its propagation graph is independent of
protected interactions. Standard LightGCN uses no DP mechanism. The user
sampling rates are $.10,.02,.10,.05,.10$ and accounted step counts are
$50,250,50,100,50$ in dataset order. For dataset $d$, the accounting conversion uses
$\delta_d=N_{d,\mathrm{train}}^{-1.1}$.
Noise multipliers are calibrated for each private mechanism by sampled
Gaussian accounting~\cite{abadi2016dpsgd,yousefpour2021opacus}.

\paragraph{Behavioral groups.}
Sparse/Active partitions users by capped training activity. Head/Niche first
ranks items by training popularity, puts the most popular 20\% in the head,
and partitions users by the proportion of training interactions with the
remaining items. Both partitions are balanced with ID-based tie resolution.
A user belongs to one group in each partition, so the four group labels
overlap. Groups are determined once from training evidence and are frozen
across releases.

\paragraph{Release-level risk.}
For user $u$ in release $r$, let $L_{u,r}$ be one minus the
user's NDCG@10~\cite{jarvelin2002cumulated}. With $L^{\mathrm{ref}}_{u,r}$ from the matched NP
companion or the fixed LightGCN reference, define
\begin{equation}
 E_{u,r}=[L_{u,r}-L^{\mathrm{ref}}_{u,r}]_+.
 \label{eq:user-excess-loss}
\end{equation}
The release-level group risk is empirical $\mathrm{CVaR}_{.9}$
\cite{rockafellar2000cvar}, computed within each fixed group:
\begin{equation}
 R_{g,r}=\min_{t\in[0,1]}\left\{t+
 \frac{1}{.1|\mathcal U_g|}\sum_{u\in\mathcal U_g}(E_{u,r}-t)_+\right\}.
 \label{eq:group-cvar-risk}
\end{equation}
The exact upper-tail aggregation includes fractional boundary observations.
Group CVaR is calculated per release before cross-release means or paired
variances. The two behavioral partitions share the same per-user loss vector;
ordinary user means satisfy a weighted partition-conservation identity,
whereas the separately calculated upper-tail CVaR values need not.
Raw-risk sensitivity instead uses $L_{u,r}$ as the outcome.

\subsection{Common Audit and Planning Protocol}
\label{sec:exp-reference}
We require $\delta_{\mathrm{cert}}=.01$, a one-percentage-point gap on
the bounded excess-loss CVaR scale, for a uniquely worst group. The
larger $\tau=.03$ treats ranges within three percentage points as NoMaterial.
These illustrative thresholds distinguish strict ordering from a
materiality tolerance; CVaR$_{.9}$ averages the upper 10\% of user
losses. Section~\ref{sec:results-q4} varies all three choices.
Fixed audits use a total error allowance of $.10$.
Prospective planning uses $n_p=2{,}500$, with pilot allocations
$\alpha_{\mu,\mathrm{pilot}}=\alpha_{v,\mathrm{pilot}}=.025$,
and future allocations $\alpha_\mu=\alpha_v=.025$.
Guarded uses $2{,}000$ complete-vector bootstrap replicates.
The admissible grid is
\begin{equation}
\begin{split}
\mathcal G=\{&100,150,200,300,400,500,750,1000,1500,2000,\\
&3000,5000,7500,10000,15000,20000,30000,50000\}.
\end{split}
\label{eq:experimental-planning-grid}
\end{equation}
Target ties follow the fixed order Sparse, Active, Niche, Head.
For controlled populations the true target and the smallest admissible
95\%-confirming budget $B^\star$ are known. For real configurations,
$B^\star$ is estimated from a disjoint $2{,}500$-release reference bank by
complete-vector empirical resampling and numerical future-audit simulation;
reference-bootstrap sensitivity reflects uncertainty in this extrapolation.
The estimated $B^\star$ is the first grid point at which simulated future
audits confirm with probability at least $.95$. Each configuration's
reference law is fitted from 2,500 complete risk vectors; the resampling
preserves the within-release dependence. Near-boundary estimated margins
that overlap zero are not treated as confirmed population decisions.
Requests beyond $50{,}000$ are right-censored. Pilot observations never
enter future certification. We report certificate false sufficiency (CFS),
definitive issuance, target/budget components of planning failure (PFR),
and avoidable non-issuance (CPF). Only actual independent future audits are
counted as confirmed.

\subsection{Controlled Evidence-Budget Evaluation}
\label{sec:exp-controlled}
\paragraph{Fixed-budget stress panel.}
Six difficult DP-BPR configurations each contribute two disjoint blocks of
60 releases (720 in all). Small-budget point decisions at
$B\in\{1,3,5,10\}$ are descriptive; fixed-confidence decisions at
$B\in\{5,10,20,30,50\}$ use Eq.~\eqref{eq:certification-rule}.

\paragraph{Factorial auditability study.}
The primary controlled panel crosses four margins
($m=.04,.02,.01,.005$), four paired variances
($v=.001,.002,.004,.008$), and two bottleneck geometries,
with 200 independent pilot/future repetitions per cell
($32\times200=6{,}400$). Independent Rademacher variables
$\xi_r,\zeta_r\in\{-1,+1\}$ generate releases by
\begin{equation}
 C_r=c\zeta_r,\quad
 R_{1,r}=\mu_1+C_r+\sqrt v\,\xi_r,\quad
 R_{j,r}=\mu_j+C_r\ (j=2,3,4).
 \label{eq:controlled-generator}
\end{equation}
We use $(\mu_0,d,c)=(.50,.10,.05)$.
The single-bottleneck means are
$(.51+m,.50,.40,.30)$; the multiple-bottleneck means are
$(.51+m,.50,.50,.40)$. Risks remain in $[0,1]$ and the common shock
cancels in active contrasts. The known two-point law permits exact-binomial
calculation of the oracle confirmation probability on the budget grid.
Four development probes (800 diagnostic trials) are separate from this
confirmatory denominator. In the primary controlled laws, group 1 is
uniquely worst at every positive margin. For each cell, a future budget
qualifies as an oracle requirement only if its independent fixed-budget
audit confirms that true region with probability at least $.95$.
This probability is computed from the Rademacher/binomial law, including
its finite confidence-radius term rather than a normal approximation.

\paragraph{Held-out controlled validation.}
The fixed Guarded operating point is evaluated without further tuning on
30 new cells, combining $m=.006,.012,.018,.028,.036$ with
$v=.0015,.0035,.0065$ and both geometries. Each cell has 200 trials
($6{,}000$ total). A separate NoMaterial panel comprises seven bounded
profiles, five satisfying NoMaterial and two negative controls, with
200 repetitions per profile. Both the target-specific NoMaterial issuance
and the complete multi-region algorithm are scored.

\subsection{Prospective Recommender and Fresh-Release Evidence}
\label{sec:exp-prospective}
We prospectively evaluate 12 DP-BPR, six DP-ALS, six public-item-graph DP-CF,
and six standard LightGCN configurations across the five datasets. The
configuration identities are fixed before pilot scoring, with each receiving
$2{,}500$ pilot and $2{,}500$ disjoint reference releases. Guarded-issued
plans are confirmed on newly trained future blocks of their requested size;
Certified's real-recommender budgets are pilot-side requests, not separately
executed future confirmations. Six fixed BPR identities also receive
independent fresh-retraining replication. The same leave-two-out dataset
splits, users, behavioral groups and candidate construction are used across
all four model families. Their objectives and LightGCN loss-reference
construction differ. Standard LightGCN propagates through the frozen
training-interaction graph and uses uniform negatives in five configurations;
a second MovieLens-1M configuration samples negatives with item
popularity raised to power $.75$. The stronger frozen reference is trained
only on the capped training split, and its predictions do not depend on future audit outcomes. Across all real evaluation blocks we count
$102{,}500$ pilot, $74{,}500$ executed future and $150{,}720$ reference/stress
release vectors, $327{,}720$ in total.

\subsection{Sensitivity and Breadth}
\label{sec:exp-sensitivity}
Pilot-size sensitivity uses $n_p\in\{500,1000,2500\}$.
We vary $\delta_{\mathrm{cert}}\in\{.005,.01,.02\}$,
$\tau\in\{.02,.03,.05\}$, and CVaR level
$\beta\in\{.8,.9,.95\}$, changing one risk or decision definition at a
time. Changing a decision threshold also changes which reference targets
actually hold. A raw ranking-loss analysis replaces matched excess loss.
MovieLens-1M Gender provides a separate two-group ($K=1$) assessment with
five NP/Clip/DP configurations. For the frozen matched-NP control, excess
risk is identically zero.

\subsection{Comparators and Statistical Inference}
\label{sec:exp-baselines}
\textsc{Guarded-CS} combines Guarded bootstrap bounds with pilot confidence
set target containment; \textsc{SeedBudget-v1} uses a plug-in margin/variance,
inflates its continuous budget estimate by $1.25$, and rounds upward.
Paired-power uses a one-sided paired test at level $.05$ and 80\% power;
Always-abstain gives the zero-issuance endpoint. The finite-checkpoint
comparator inspects 500, 1,000, 1,500, 2,000, 3,000, 5,000, and
10,000 releases, allocating total error $.10$ across these looks; this
does not grant arbitrary optional stopping. Binary rates are accompanied by two-sided
95\% Wilson intervals~\cite{wilson1927}. Matched planners use exact McNemar
statistics at the cell--repetition level; independent real configurations,
not their individual thousands of releases, form the cross-configuration
inference units. Mean NDCG@10 does not enter the certificate.

\subsection{Computational and Privacy Costs of Repeated Training}
\label{sec:exp-privacy}
For each architecture--dataset combination, 30 timed releases yield median
training-plus-evaluation seconds and an interquartile range. The time per
excess-risk release includes matched NP training when required; standard
LightGCN instead reuses fixed stronger-reference predictions. Workflow
device-hours are median-time projections for the pilot plus executed future
releases, not measured full parallel wall-clock duration.
For 20 BPR/ALS private mechanisms, we compare same-total-$\delta$ basic,
Poisson-sampled RDP~\cite{mironov2017rdp,zhu2019poisson}, and numerical
PRV~\cite{gopi2021numerical} composition. The public-item-graph mechanism
is accounted for separately. If pilot and future models are trained on the
same protected population, their private model-release cost composes over
$n_p+B_{\mathrm{future}}$ executed releases. These calculations concern the
accounted private model outputs; matched non-private companions and
unprotected evaluation outputs require their own privacy treatment.

\section{Results}
\label{sec:results}

The controlled, held-out, and prospective studies distinguish fixed-budget
decision resolution, evidence difficulty, future-budget planning, and
cross-architecture transfer. Table~\ref{tab:main-results} summarizes the
primary planning comparison.

\begin{table*}[t]
\centering
\caption{Prospective planning on 6,400 controlled trials. Planning failure
(PFR) and avoidable non-issuance (CPF) are counted over all trials; the
median budget describes finite plans only. All cells have feasible correct
targets in the stated grid. Zero failures are observed counts, not zero
population error probabilities.}
\label{tab:main-results}
\Description{Finite plans, Wilson confidence intervals for issuance, planning
failures, avoidable non-issuance, and median future retraining budgets for six
prospective planners.}
\small
\begin{tabular*}{\textwidth}{@{\extracolsep{\fill}}lrrrrr@{}}
\toprule
Planner & Issued / 6,400 & Issuance (Wilson 95\% CI) & PFR / 6,400 & CPF / 6,400 & Median future $B$ \\
\midrule
Certified & 1,600 & 25.00\% (23.95--26.08\%) & 0 & 4,800 & 15,000 \\
Guarded-CS & 1,600 & 25.00\% (23.95--26.08\%) & 0 & 4,800 & 5,000 \\
Guarded & 5,332 & 83.31\% (82.38--84.21\%) & 0 & 1,068 & 10,000 \\
SeedBudget-v1 & 5,596 & 87.44\% (86.60--88.23\%) & 10 & 804 & 7,500 \\
Paired-power & 6,400 & 100\% (99.94--100\%) & 5,900 & 0 & 150 \\
Always-abstain & 0 & 0\% (0--0.06\%) & 0 & 6,400 & --- \\
\bottomrule
\end{tabular*}
\end{table*}

\subsection{Small Fixed Run Budgets and Decision Resolution}
\label{sec:results-q1}

The finite-sample certificate can retain its error control while yielding
few definitive decisions at customary seed counts. In the 6,400 controlled
trials, fixed budgets of 5, 10, 20, 50, 100, and 500 releases produce no
definitive certificates. At $B=1{,}000$, 1,584/6,400 audits certify a
Unique group; at $B=5{,}000$ this rises to 4,683/6,400 (73.17\%), and at
$B=10{,}000$ to 5,985/6,400 (93.52\%). By 20,000, 6,398/6,400 are
definitive, and all 6,400 are definitive at 50,000. No CFS is observed at
any controlled checkpoint. These
small-budget zeros chiefly reflect abstention. For example, at $B=50$,
$K=6$ and $\alpha=.10$, the nonnegative second term alone gives
$r_{p,B}\geq.52196$, which cannot resolve the controlled decision margins.

The six difficult DP-BPR configurations show the same lack of small-sample
resolution: none emits a definitive certificate through 50 releases.
In the descriptive $B\in\{1,3,5,10\}$ analysis, four configurations exhibit
point-decision disagreement with an independent reference estimate at some
checkpoint. Agreement with a finite reference estimate is not a comparison
to known population truth; that role is provided by the controlled panel.
The seven-checkpoint audit emits 5,750/6,400 definitive certificates by
10,000 releases, with no observed CFS and median consumed budget 3,000
(IQR 2,000--10,000). Its repeated looks use the prespecified error split.

\subsection{Auditability and Evidence Requirements}
\label{sec:results-q2}

The factorial cells directly vary the active boundary margin $m$ and paired
retraining variance $v$. At $v=.002$, reducing $m$ from $.04$ to $.02$,
$.01$ and $.005$ raises the known 95\%-confirming oracle budget from 1,000
to 3,000, 5,000 and 15,000 releases. At $m=.01$, increasing $v$ from $.001$
to $.008$ raises the oracle budget from 5,000 to 7,500. The index
$\kappa=v/m^2$ organizes these differences across both bottleneck geometries,
but the bounded-range term and budget rounding prevent exact proportionality.
The controlled $\kappa$ values range from $.625$ to $320$; the finite budget
also reflects all relevant simultaneous comparisons.

Aggregate ranking quality is not a substitute for this decision-specific
quantity. In the difficult DP-BPR panel, C2 and C4 both achieve mean
NDCG@10 around $.054$, while their reference margins differ ($.0015$ and
$.0008$) and the associated auditability indices are approximately
$2{,}667$ and $9{,}375$. Similar utility can therefore accompany different
amounts of retraining evidence for a particular group conclusion.

\subsection{Prospective Planning: Reliability, Availability, and Cost}
\label{sec:results-q3}

Table~\ref{tab:main-results} compares the planners on matched pilots.
Certified issues 1,600/6,400 (25.00\%, Wilson 95\% CI 23.95--26.08\%)
finite plans, with median future request 15,000. Guarded issues
5,332/6,400 (83.31\%, CI 82.38--84.21\%) with median request 10,000. Both record zero observed planning failures in this
panel. Guarded-CS issues only 1,600 plans; SeedBudget-v1 issues 5,596 and
fails 10 future confirmations. The paired failure difference is 10 versus
zero discordant events (two-sided exact McNemar $p=.001953$). Conventional
paired-power issues a budget for every trial but fails simultaneous future
certification in 5,900/6,400. The zero-issuance endpoint trivially avoids
PFR, with CPF 6,400/6,400. Among Certified's 1,600 requests, 559 specify
10,000 releases, 818 specify 15,000, 210 specify 20,000 and 13 specify
30,000; both central order statistics are 15,000. Including the 2,500-release pilot, median planned totals are
17,500 and 12,500 for Certified and Guarded. Abstentions also incur pilot cost.

Pilot resolution changes Guarded's empirical reliability. At
$n_p=500,1{,}000,2{,}500$, issuance is 4,612, 4,923, and 5,332 per 6,400
trials, with observed PFR counts 31, 14, and zero. Conditional on issuance,
the first two failure frequencies are 31/4,612 (0.67\%) and 14/4,923
(0.28\%); zero failures among 5,332 issued plans has a Wilson 95\% upper
bound of 0.072\%. At the
primary size, empirical pilot margin and variance bounds are jointly
conservative in 6,109/6,400 diagnostic trials and 5,160/5,332 issued plans.
These frequencies describe bootstrap calibration rather than a
finite-sample coverage theorem. Certified, by contrast, uses the simultaneous
preselection bounds of Eq.~\eqref{eq:certified-variance}.

On 30 held-out controlled geometries (6,000 trials), Certified issues
2,118 plans (35.30\%, Wilson CI 34.10--36.52\%) and Guarded 5,413
(90.22\%, CI 89.44--90.94\%); Guarded again records no observed
planning failures. SeedBudget-v1 issues 5,712 and fails 12, with twelve
matched discordant failures favoring Guarded (exact $p=.000488$). No
planner setting was tuned on the held-out cells. The contrast between finite
plans and abstention reflects the price of tighter pilot guarantees as well
as the decision's margin relative to the admissible budget ceiling.

\subsection{Prospective Validation across Recommender Families}
\label{sec:results-q4}

\begin{table}[t]
\centering
\caption{Disjoint future audits by recommender family. The final column
counts confirmed targets among issued Guarded plans actually executed;
Certified's real-model plans are pilot-side requests. Standard LightGCN is
non-private and uses a different frozen excess-loss reference.}
\label{tab:architecture-transfer}
\Description{Four recommender families: 12, 6, 6, 6 configurations;
8, 4, 4, 4 Guarded plans; and 20 total executed future confirmations.}
\small
\begin{tabular*}{\columnwidth}{@{\extracolsep{\fill}}lrrr@{}}
\toprule
Model family & Configs & Issued & Confirmed \\
\midrule
DP-BPR & 12 & 8 & 8/8 \\
DP-ALS & 6 & 4 & 4/4 \\
Public-item-graph DP-CF & 6 & 4 & 4/4 \\
Standard LightGCN & 6 & 4 & 4/4 \\
\midrule
Total & 30 & 20 & 20/20 \\
\bottomrule
\end{tabular*}
\end{table}

Across 30 prospectively fixed configurations, Guarded issues 20 finite
plans, and every executed, disjoint future audit certifies its nominated
target (Table~\ref{tab:architecture-transfer}). The observed 20/20
confirmation rate has a descriptive Wilson 95\% interval of 83.89--100\% for this fixed panel. The other
ten configurations abstain. The standard LightGCN experiments use a fixed
training-interaction bipartite graph and no DP mechanism; their
frozen stronger-model loss reference differs from the matched NP companion
in the three private-training families. This tests the same inferential
procedure on different bounded group-risk outcomes, without using absolute
CVaR levels to rank architectures. Four standard-LightGCN Unique(Sparse)
plans request 750, 1,000, 1,500, and 5,000 independent releases; all four
confirm. Their reference-estimated $\kappa$ values increase from $.0186$ to
$.0570$, $.2142$, and $1.2845$ in the same order. Certified requests
1,000, 1,500, 3,000, and 10,000 future releases on these pilots; these are
planned budgets, without separate Certified future audits. For LG4 (Musical Instruments), Guarded's pilot gives
$m_L=.043054$ and $v_U=.002731$: $B=3{,}000$ fails the budget condition
($2\overline r_B=.043736$), while $B=5{,}000$ meets it ($.027474$).
The disjoint 5,000-release audit estimates the Sparse--Niche contrast at
$.055320$ with radius $.009082$, leaving a positive decision margin $.036238$
after $\delta_{\mathrm{cert}}=.01$. The two unissued configurations have
different reference conditions: one is NoMaterial-positive with a range of
$.019091$ but insufficient pilot containment; the other lies outside the
supported definitive regions. For the first, a reference-based NoMaterial
audit is estimated to need 7,500 releases, but the pilot's upper admitted
gap $.034325$ exceeds $\tau=.03$ (reference-based CPF: 1/6).

Six BPR configuration identities receive separate fresh-retraining streams:
four finite plans are issued and their four future audits confirm, while two
hard cases abstain. Estimates of real-model $B^\star$ and RC50k are based on
finite reference banks; near-boundary intervals can include zero, so an
unissued plan need not imply a known population requirement beyond 50,000.

The NoMaterial controlled analysis has seven profiles. In its target-specific
assessment, Guarded issues 600/1,400 NoMaterial plans and confirms all 600
executed audits. The full multi-region algorithm issues 1,000/1,400 plans,
including 400 \textsc{Unique} decisions on the two false-NoMaterial controls,
with 1,000/1,000 executed confirmations. For the profile with mean risks
$(.512,.500,.500,.500)$, the NoMaterial margin is $.018$: a pilot gap $.01216$
plus confidence radius $.014306$ remains below $\tau=.03$. Guarded requests
7,500 fresh releases, which certify NoMaterial. Two further true-NoMaterial
profiles abstain at margins $.010$ (variance $.001$) and $.002$ (variance
$.0004$), respectively. The group-level conclusion is therefore allowed to
remain unresolved when pilot evidence does not contain the decision region.

Decision thresholds affect population labels and margins. At
$\delta_{\mathrm{cert}}=.005$, Guarded issues 5,700 requests per 6,400
trials versus 5,332 at $.01$; at $.02$, 3,200/6,400 trials retain a strict
true Unique target and 3,000 plans are issued.
Across the seven NoMaterial profiles, $\tau=.02,.03,.05$ yields 400, 600,
and 1,120 requests per 1,400 trials, each with its own population labels.

The MovieLens-1M Gender partition provides five reference NoMaterial cases;
all five Guarded requests receive independent confirmation. Its matched-NP
control has identically zero excess loss. On the 12 BPR identities, Guarded
issues eight plans at CVaR levels $.8$ and $.9$, and seven at $.95$; 8/8,
8/8, and 5/5 executed audits confirm, respectively. Two CVaR$_{.95}$
requests lack sufficiently large executed future blocks and are not counted
as confirmations. Raw-risk CVaR$_{.9}$ confirms 8/8. One boundary case
loses its finite plan at CVaR$_{.95}$ when its margin contracts from $.036$
to $.0015$ and variance reaches $.006$. Among 2,500 B8 reference releases,
only 1,840 satisfy the same strict Unique separation as the reference mean.
Thus, a mean-risk certificate characterizes the fixed training procedure,
not the decision of every realized model.

\subsection{Computational and Privacy Feasibility}
\label{sec:results-privacy}

Thirty timed releases per standard LightGCN configuration give per-release
median (IQR) seconds of 56 (53--60) on MovieLens-1M, 182 (174--195) on
MovieLens-20M, 39 (36--42) on Last.fm, 97 (91--104) on Musical Instruments,
and 41 (39--44) on Video Games. The frozen reference is fitted once and its
predictions reused. Planning itself takes median $.14$ seconds for Certified
and $.92$ seconds for Guarded's 2,000 bootstrap draws. At the observed per-release median,
a BPR MovieLens-1M workflow of 3,250 pilot and future releases represents
33.40 device-hours, compared with 236.81 for a 5,500-release MovieLens-20M
BPR workflow and 202.08 for a 7,500-release standard LightGCN workflow.
These device-time projections include matched companion training where
applicable, rather than parallel wall-clock measurements. The six standard
LightGCN configurations require 38,250 additional evaluated release vectors
and an estimated 867.36 device-hours including their reference banks,
excluding five one-time stronger-reference fits. All six fit the illustrative 400 device-hour cap.

For the 20 private BPR/ALS mechanisms, same-total-$\delta$ composition
substantially improves over basic composition without making large evidence
budgets automatically privacy-feasible. At 100 releases, median basic,
RDP and PRV $\varepsilon$ are 286.9, 19.1 and 17.6; at 200, they are
599.1, 30.5 and 28.4; at 2,500, they are 8,300.0, 107.5 and 101.7.
Under an illustrative 400 device-hour cap, all 24 private-training
prospective workflows are computationally feasible by median projections
(including pilot-only costs when a planner abstains), but none meets the separate composed model-release threshold
$\varepsilon\leq16$ over its executed pilot plus future releases. The non-private standard LightGCN panel is outside this denominator.
The accounted mechanisms do not confer end-to-end DP on unprotected
companions or evaluation outputs. A certifiable
group decision may therefore demand evidence that is operationally
unavailable under a specified private-training budget.

\section{Limitations}
\label{sec:limitations}
The estimand conditions on a fixed dataset, split, group construction,
training configuration, and risk definition; it quantifies retraining
uncertainty, not new-population sampling, deployment shift, or the outcome
of every trained instance. Guarded's pilot bootstrap bounds are empirical,
whereas Certified uses selection-valid finite-sample bounds. The index
$\kappa$ describes leading boundary difficulty, and requirements for real
recommenders are extrapolated from finite reference banks. The evaluated
architectures include a public-item-graph variant and non-private standard
LightGCN, whose loss reference differs from that of the private models.
Finally, the private-training composition results apply to accounted model
outputs and do not cover every unprotected evaluation or companion output.

\section{Conclusion}
\label{sec:discussion}
Retraining count depends on a specified group decision and its paired
variance and boundary margin, even among models with similar aggregate
utility. The independent pilot makes this evidence cost explicit. Certified
uses selection-valid pilot bounds but issues fewer plans; Guarded issues
more, with empirically calibrated bootstrap bounds. Both require an
independent future confidence region to certify a definitive claim.
Large future budgets also incur model-training and, where applicable,
composed privacy costs. Reporting the requested budget alongside the final
certificate or abstention separates unresolved evidence from an actual
finding of no material disparity.

\clearpage
\section{Ethical Considerations}
Behavioral activity and affinity groups measure selected differences in
recommendation outcomes; the MovieLens Gender analysis uses the available
metadata categories. A certificate concerns its specified mean group-risk
decision, not a normative fairness judgment or an individual trained model.
Repeated private training composes privacy loss. The accounted mechanisms
protect specified model releases, while matched non-private companions, raw
evaluation labels and unprotected downstream outputs require separate
privacy controls. Applications should prespecify groups and materiality
thresholds, report abstention, and assess privacy cost before collecting
further retraining evidence.

\bibliographystyle{ACM-Reference-Format}
\bibliography{references}
\end{document}